\documentclass[letterpaper]{article} 
\usepackage{aaai2027}  
\usepackage[hyphens]{url}  
\usepackage{graphicx} 
\usepackage{natbib}  
\usepackage{caption} 
\usepackage{amsmath}
\usepackage{amssymb}
\usepackage{multirow}
\usepackage{booktabs}
\usepackage{array}
\usepackage{tabularx}
\usepackage[table]{xcolor}

\definecolor{bestblue}{RGB}{31,91,140}
\definecolor{highlight_blue}{RGB}{237, 242, 242}

\title{Hard Cases Need More Experts: \\ Boundary-Aware MoE for Action Quality Assessment}

\author{Guoqing Yu\textsuperscript{1}, Xianbing Zhao\textsuperscript{2}\corresponding, Buzhou Tang\textsuperscript{1,3}\corresponding}
\affiliations{
    \textsuperscript{1}Harbin Institute of Technology, Shenzhen\\
    \textsuperscript{2}Jiangnan University\\
    \textsuperscript{3}Peng Cheng Laboratory\\
    yuguoqing2025@163.com, zhaoxianbing\_hitsz@163.com, tangbuzhou@hit.edu.cn
}

\begin{document}

\maketitle

\begin{abstract}
Action Quality Assessment (AQA) aims to automatically evaluate the quality of human actions and is widely used in competitive sports, medical rehabilitation, and skill training, where relative quality relationships among samples are crucial. However, existing methods typically devote the same inference and training effort to all samples, without prioritizing samples with high ranking uncertainty. Given empirical evidence that samples in dense regions of the quality space exhibit more frequent pairwise ranking errors, we define these regions as ranking uncertainty boundaries and these samples as boundary samples. Although regression error may seem an intuitive measure of sample difficulty, it is unreliable for identifying boundary samples, highlighting the need for explicit identification and prioritization. Accordingly, we propose Boundary-Aware Mixture of Experts (BAMoE), which allocates more modeling capacity to boundary samples through a Boundary Difficulty Estimator (BDE) and a Difficulty-Conditioned Router (DCR). Specifically, BDE predicts the boundary difficulty from coarse-grained temporal features, while DCR adaptively adjusts the number of effective experts through a temperature mechanism. This design assigns more effective experts to hard cases with high ranking uncertainty, transforming expert collapse in mixture of experts training into controllable modeling capacity allocation. Furthermore, we introduce Boundary-Prioritized Training (BPT), which combines boundary difficulty with regression error to increase the training frequency of high-priority samples. Experiments on three benchmarks demonstrate that BAMoE outperforms or matches state-of-the-art methods.
\end{abstract}

\section{Introduction}

\begin{figure}[t]
    \centering
    \includegraphics[width=\columnwidth]{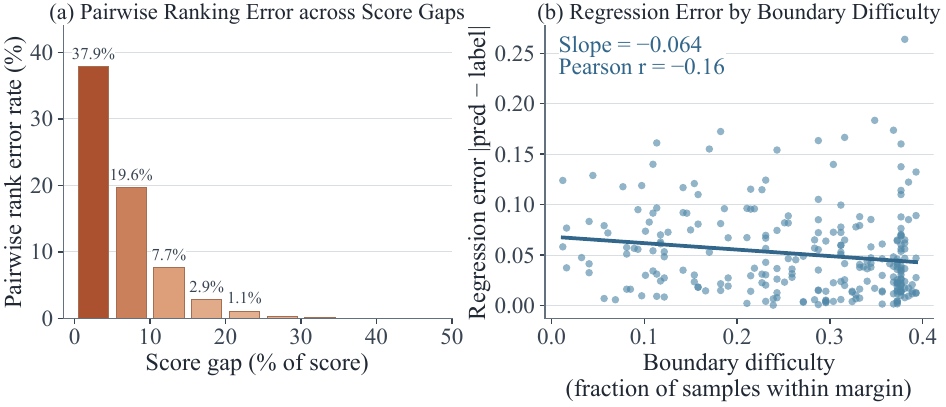}
    \caption{Motivation evidence based on PAMFN predictions on the FS1000 test set. (a) Ranking error rates are significantly higher for close-score pairs, indicating that AQA ranking uncertainty is dominated by samples with subtle quality differences. (b) The near-zero fitted slope and low Pearson correlation coefficient indicate no clear linear relationship between regression error and boundary difficulty.}
    \label{fig:motivation}
\end{figure}

As a fundamental problem in computer vision and multimedia analysis, Action Quality Assessment (AQA) has garnered extensive attention in recent years \cite{parmar2017learning,Parmar_2019_CVPR,xu2025comprehensive}. It spans a wide range of applications, from sports performance scoring \cite{xia2023skating}, medical rehabilitation assessment \cite{capecci2019kimore}, and artistic performance analysis \cite{chen2025visual}, to skill training feedback \cite{gao2014jigsaws}. Unlike action recognition, which focuses primarily on identifying action categories, AQA evaluates how well an action is performed and therefore requires models to capture action semantics and fine-grained execution quality. In real AQA scenarios, models need not only to predict scores accurately but also to assess the relative quality ranking among samples precisely. Samples with clearly different quality levels are usually easy to rank, whereas close-score samples often differ only in subtle aspects such as motion amplitude, stability, rhythm, or completion details. To examine this issue, we analyze predictions from PAMFN \cite{zeng2024multimodal} on the FS1000 test set \cite{xia2023skating}, with the results shown in Figure~\ref{fig:motivation}. Figure \ref{fig:motivation}(a) shows that pairs with smaller score gaps have higher ranking error rates, indicating that the principal ranking uncertainty in AQA arises from samples with subtle quality differences in dense regions of the quality space. Therefore, we define samples located in these ranking uncertainty boundary regions as boundary samples and use the fraction of neighboring samples within a score margin as their boundary difficulty. Figure \ref{fig:motivation}(b) further shows that regression error does not exhibit a clear linear relationship with ground-truth boundary difficulty, indicating that boundary samples cannot be reliably identified by regression error. How to explicitly identify such samples and allocate greater modeling capacity to them is therefore a key issue for improving the fine-grained assessment capability of AQA.

In recent years, numerous studies have sought to enhance AQA models through temporal modeling, modality fusion, and semantic assistance. Based on their modeling paradigms, existing AQA methods can be broadly categorized into three groups: 1) Unimodal temporal modeling methods. These approaches primarily rely on video features, enhancing action quality representations through temporal parsing, graph modeling, or contrastive learning \cite{pirsiavash2014assessing,xu2019learning,yu2021group,bai2022action,liu2025adaptive}. 2) Multimodal fusion methods. Video, optical flow, and audio respectively provide appearance, motion, and rhythm cues. Multimodal methods integrate this complementary information to improve long-video AQA capability \cite{2021Parameter,xia2023skating,zeng2024multimodal,xu2025comprehensive,wang2025beats,xu2026mcmoe}. 3) Semantics-enhanced methods. Recent works further introduce textual knowledge or quality-guided representations to assist the model in understanding action standards \cite{0Language,gedamu2024visual,xu2025quality}. Despite these advances, they still suffer from three critical limitations: i) they allocate the same inference and training effort to all samples regardless of ranking difficulty, wasting effort on easy samples while providing insufficient effort for hard samples; ii) they lack an explicit definition and identification mechanism for hard samples, since regression error alone cannot indicate whether a sample lies in a ranking uncertainty boundaries; iii) some methods introduce additional annotations unavailable in the original datasets, such as textual knowledge, substantially increasing annotation costs.

To address the above issues, we propose a novel Boundary-Aware Mixture of Experts (BAMoE) framework that enables difficulty-adaptive AQA by incorporating boundary difficulty into both inference and training. First, a lightweight Boundary Difficulty Estimator (BDE) uses coarse-grained temporal features to estimate the degree of each sample in the ranking uncertainty boundaries, thereby determining its boundary difficulty. A Difficulty-Conditioned Router (DCR) then converts the predicted boundary difficulty into a softmax temperature: samples with low boundary difficulty are modeled predominantly by a few experts under low-entropy routing, whereas samples with high boundary difficulty are collaboratively modeled by more effective experts under high-entropy routing. In this way, BAMoE transforms expert collapse in MoE into a controllable allocation of modeling capacity, with boundary difficulty determining the number of effective experts. During training, Boundary-Prioritized Training (BPT) combines boundary difficulty with prediction error to determine sampling priority while maintaining basic coverage of low-priority samples. Through the synergy of BDE, DCR, and BPT, BAMoE concentrates limited model capacity and training budget on boundary samples that are more discriminatively valuable yet harder to distinguish.

The main contributions of this work are summarized as follows:

\begin{itemize}
    \item We propose BAMoE, an adaptive AQA framework that unifies BDE, DCR, and BPT to allocate more modeling capacity to hard samples in dense quality regions with high ranking uncertainty.
    \item Empirical analysis indicates that sample difficulty in AQA cannot be simply characterized by regression error and should instead be determined by boundary difficulty. Based on this insight, BAMoE explicitly estimates boundary difficulty without additional annotations, providing an appropriate reference for allocating modeling capacity.
    \item We conduct several experiments and visualizations on three standard AQA benchmarks, i.e., FS1000, Fis-V, and RG. The results show that BAMoE outperforms or matches state-of-the-art methods.
\end{itemize}

\begin{figure*}[t]
    \centering
    \includegraphics[width=\textwidth]{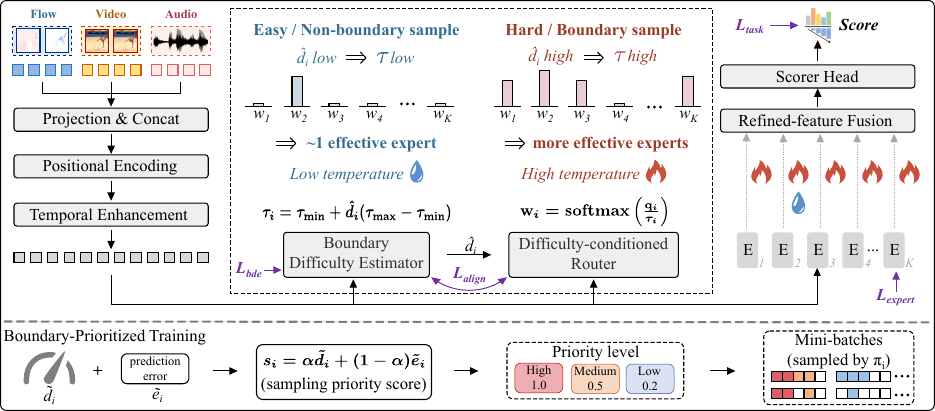}
    \caption{Overall framework of BAMoE. BAMoE consists of multimodal temporal encoding, boundary-aware mixture of experts (including BDE and DCR), and boundary-prioritized training (BPT). BDE estimates boundary difficulty from multimodal temporal representation, DCR adjusts the entropy of expert weights through a temperature mechanism, and BPT increases the sampling frequency of samples with high priority. Note that easy/non-boundary and hard/boundary samples in this work refer to samples with relatively low and high boundary difficulty, respectively.}
    \label{fig:framework}
\end{figure*}

\section{Related Work}

\subsection{Action Quality Assessment}

AQA aims to assess how well human actions are performed and therefore requires finer-grained discrimination than action recognition. Early methods mainly rely on unimodal visual cues and improve quality representation through temporal modeling, score regression, or contrastive learning \cite{pirsiavash2014assessing,parmar2017learning,Parmar_2019_CVPR,xu2019learning,yu2021group,bai2022action}, while later works further introduce graph structures, hierarchical reasoning, and adaptive spatiotemporal modeling to capture action phases and local errors \cite{zhou2023hierarchical,zhou2024cofinal,liu2025adaptive}. Recent multimodal methods exploit video, optical flow, audio, or textual descriptions to provide complementary cues for appearance, motion, rhythm, and scoring criteria \cite{2021Parameter,xia2023skating,wang2025beats,zeng2024multimodal,xu2025comprehensive,du2023learning,gedamu2024visual,xu2025quality}. Despite these advances, most existing AQA pipelines still process all samples with a uniform capacity, leaving boundary samples with high ranking uncertainty and subtle quality differences insufficiently modeled.

\subsection{Mixture of Experts}

Mixture of Experts (MoE) improves model capacity and conditional computation by sparsely routing input features to one or more specialized experts \cite{jacobs1991adaptive}. In multimodal learning, MoE is commonly used to model modality, task, or scenario heterogeneity \cite{bao2022vlmo,mustafa2022multimodal,zhong2024moextend,wu2024routing}. Recent AQA work also introduces expert mechanisms for modality completion, or expert fusion \cite{xu2026mcmoe}. These methods address modality fusion or representation completion, with little emphasis on sample-level ranking uncertainty. Prior work \cite{huang2024harder} suggests harder inputs may need more experts. Its router uses confidence thresholds to select a discrete set of experts without explicitly defining input difficulty. BAMoE instead continuously adjusts the number of effective experts by modulating the router temperature according to boundary difficulty. Unlike curriculum learning or hard example mining, which primarily adjusts training data according to predefined difficulty, loss, or confidence \cite{bengio2009curriculum,kumar2010selfpaced,shrivastava2016training,lin2017focal}, BAMoE links boundary difficulty to inference-time expert participation and training-time sampling priority.

\section{Method}

This section introduces BAMoE. We first define the task and the overall framework, and then present Temporal Encoding, BDE, MoE, DCR, BPT, and the optimization objective.

\subsection{Problem Definition and Overall Framework}

Consider a dataset with $N$ samples $\mathcal{D}=\{(\mathbf{x}_i,y_i)\}_{i=1}^{N}$, where $\mathbf{x}_i$ is the $i$-th sample and $y_i\in\mathbb{R}$ is its quality score. For multimodal AQA, we use video, optical flow, and audio modalities, denoted as $m\in\mathcal{M}=\{v,f,a\}$. The temporally aligned backbone feature of modality $m$ is $\mathbf{X}_{i}^{m}\in\mathbb{R}^{T\times C_m}$, where $T$ is the sequence length and $C_m$ is the feature dimension. The goal is to learn a scoring function $F(\cdot)$ that predicts $\hat{y}_i=F(\mathbf{x}_i)$ while preserving both score accuracy and relative quality relationships.

The overall process can be written as
\begin{equation}
\hat{y}_i = F(\mathbf{x}_i) = h\big(\mathrm{Pool}(\mathbf{Z}_i)\big),
\end{equation}
where $\mathbf{Z}_i$ is the representation after modeling and fusion, $\mathrm{Pool}(\cdot)$ is mean pooling, and $h(\cdot)$ is a lightweight MLP scorer head. The following modules define how $\mathbf{Z}_i$ is constructed.

\subsection{Multimodal Temporal Encoding}

For each modality $m\in\mathcal{M}$, a modality-specific projection layer $\phi_m(\cdot)$ maps the input feature to a shared latent space:
\begin{equation}
\mathbf{H}_{i}^{m}=\phi_m(\mathbf{X}_{i}^{m})\in\mathbb{R}^{T\times D},
\end{equation}
where $\phi_m(\cdot)$ is a lightweight MLP and $D$ is the shared hidden dimension. We concatenate the projected modality features and add sinusoidal positional encoding $\mathbf{P}\in\mathbb{R}^{T_{all}\times D}$:
\begin{equation}
\mathbf{H}_{i}=\mathrm{Concat}\left(\mathbf{H}_{i}^{v},\mathbf{H}_{i}^{f},\mathbf{H}_{i}^{a}\right)+\mathbf{P},
\end{equation}
where $T_{all}=3T$. A shared temporal enhancement module $E_s(\cdot)$ then models cross-modal temporal dependencies:
\begin{equation}
\mathbf{C}_i=E_s(\mathbf{H}_i)\in\mathbb{R}^{T_{all}\times D}.
\end{equation}
The resulting coarse-grained representation $\mathbf{C}_i$ contains complementary appearance, motion, and rhythm cues.

\subsection{Boundary Difficulty Estimator}

To explicitly estimate the degree to which the sample lies in ranking uncertainty boundaries, we design BDE. It first applies mean pooling to obtain $\mathbf{c}_i$ and predicts boundary difficulty through a MLP $g_d(\cdot)$ and a sigmoid activation $\sigma$:
\begin{equation}
\mathbf{c}_i=\mathrm{Pool}(\mathbf{C}_i)\in\mathbb{R}^{D}, \quad \hat{d}_i=\sigma\left(g_d(\mathbf{c}_i)\right)\in[0,1].
\end{equation}
A higher predicted boundary difficulty $\hat{d}_i$ indicates a denser local score distribution, and greater ranking difficulty, and thus calls for stronger expert modeling.

To train BDE without additional manual annotations, we construct derived auxiliary targets from the score distribution of each training batch. Given a batch $\mathcal{B}$ with size $B$, the ground-truth boundary difficulty of sample $i$ is
\begin{equation}
d_i=\frac{1}{B}\sum_{j\in\mathcal{B}}\mathbb{I}\left(|y_i-y_j|<\delta\right),
\end{equation}
where $\delta$ is a score margin. Thus, $d_i$ measures the fraction of batch samples within the score margin and serves as ground-truth boundary difficulty without additional manual annotations. Compared with binary categorization, $d_i$ gives a continuous estimate of sample difficulty and better matches the gradual nature of AQA ranking uncertainty. The BDE loss is
\begin{equation}
\mathcal{L}_{\mathrm{bde}}=\frac{1}{B}\sum_{i\in\mathcal{B}}\left(\hat{d}_i-d_i\right)^2.
\end{equation}

\subsection{Mixture of Experts}

We construct $K$ temporal experts $\{E_k\}_{k=1}^{K}$, whose total number remains constant but effective counts vary with sample difficulty. Each expert is a Transformer encoder layer with independent parameters and refines the same input $\mathbf{C}_i$:
\begin{equation}
\mathbf{U}_{i,k}=E_k(\mathbf{C}_i), \quad k=1,2,\ldots,K,
\end{equation}
where $\mathbf{U}_{i,k}\in\mathbb{R}^{T_{all}\times D}$. Different experts can refine temporal features such as motion amplitude, stability, rhythm, and completion details. We impose no explicit semantic roles on the experts, whose specialization is induced mainly by gradient allocation conditioned on samples.

To maintain the basic scoring capability of each expert, we apply the shared scoring head $h(\cdot)$ to every expert output:
\begin{equation}
\hat{y}_{i,k}=h\left(\mathrm{Pool}(\mathbf{U}_{i,k})\right),
\end{equation}
where $\hat{y}_{i,k}$ is the quality score predicted by the $k$-th expert. We supervise all expert predictions with the expert loss
\begin{equation}
\mathcal{L}_{\mathrm{expert}}=\frac{1}{BK}\sum_{i\in\mathcal{B}}\sum_{k=1}^{K}\left(\hat{y}_{i,k}-y_i\right)^2.
\end{equation}
This auxiliary loss allows every expert to retain basic scoring capability.

\subsection{Difficulty-Conditioned Router}

Traditional MoE routes each input to a fixed number of experts and therefore cannot adapt to continuously varying boundary difficulty. In contrast, DCR adjusts the routing weights based on the difficulty predicted by BDE, allowing samples with higher boundary difficulty to be jointly modeled by more effective experts. The router first generates logits from the pooled representation and predicted difficulty:
\begin{equation}
\mathbf{q}_i=r\!\left([\mathbf{c}_i\,\Vert\,\hat{d}_i]\right)\in\mathbb{R}^{K},
\end{equation}
where $[\cdot\Vert\cdot]$ denotes concatenation and the MLP $r(\cdot)$ outputs $K$ logits $\mathbf{q}_i=[q_{i,1},\ldots,q_{i,K}]$. Boundary difficulty determines the routing temperature:
\begin{equation}
\tau_i=\tau_{\min}+\hat{d}_i\left(\tau_{\max}-\tau_{\min}\right),
\end{equation}
where $0<\tau_{\min}<\tau_{\max}$, so greater difficulty produces a higher temperature. The final routing weights are
\begin{equation}
\begin{aligned}
w_{i,k}&=\left[\operatorname{Softmax}\!\left(\frac{\mathbf{q}_i}{\tau_i}\right)\right]_k=\frac{\exp(q_{i,k}/\tau_i)}{\sum_{l=1}^{K}\exp(q_{i,l}/\tau_i)}.
\end{aligned}
\end{equation}
Temperature scales logit differences. For experts $k$ and $l$, $w_{i,k}/w_{i,l}=\exp((q_{i,k}-q_{i,l})/\tau_i)$. Low temperatures amplify these differences among experts, producing sharp distributions in which large logits dominate, while high temperatures compress the differences and make expert weights smoother and more uniform.

Traditional MoE may suffer from expert collapse as the router repeatedly favors a few experts, creating positive feedback that reduces the participation of others. Rather than preventing this tendency, DCR harnesses it through temperature-controlled soft routing. Although all experts participate in the forward pass, easy samples produce concentrated routing weights, causing only a few experts to contribute substantially while the others receive negligible task-loss gradients due to their extremely low routing weights and gradually become inactive. In contrast, hard samples produce more uniform weights, allowing more experts to receive meaningful gradients and develop. Consequently, DCR assigns fewer effective experts to easy samples and more to hard samples, transforming uncontrolled expert collapse into adaptive capacity allocation.

We use the reciprocal Simpson index, a common measure in MoE, to quantify the number of experts that make actual contributions \cite{simpson1949measurement,hill1973diversity,vahidi2026dirmoe}:
\begin{equation}
N_{\mathrm{eff}}(i)=\frac{1}{\sum_{k=1}^{K}w_{i,k}^{2}}, \quad N_{\mathrm{eff}}(i)\in[1,K].
\end{equation}
It approaches 1 for a one-hot distribution and $K$ for a uniform distribution, continuously measuring effective expert participation.

The final refined fused representation is
\begin{equation}
\mathbf{Z}_i=\sum_{k=1}^{K}w_{i,k}\mathbf{U}_{i,k}.
\end{equation}

To align boundary difficulty with expert participation, we define the routing weight entropy:
\begin{equation}
H_i=-\sum_{k=1}^{K}w_{i,k}\log w_{i,k}.
\end{equation}
Here, $H_i\in[0,\log K]$ is the actual entropy. Since $\hat{d}_i\in[0,1]$, $\hat{d}_i\log K$ is the target entropy representing routing fully controlled by boundary difficulty. The alignment loss is
\begin{equation}
\mathcal{L}_{\mathrm{align}}=\frac{1}{B}\sum_{i\in\mathcal{B}}\left(H_i-\hat{d}_i\log K\right)^2.
\end{equation}
This loss matches the actual and target entropies, strengthening the control of boundary difficulty over expert weights.

\subsection{Boundary-Prioritized Training}

To allocate more training resources to hard samples, we design BPT. BPT determines sampling priority according to predicted boundary difficulty and absolute regression error, whose normalized values are $\tilde{d}_i$ and $\tilde{e}_i$. The sampling-priority score $s_i$ is defined as
\begin{equation}
s_i=\alpha\tilde{d}_i+(1-\alpha)\tilde{e}_i,
\end{equation}
where $\alpha\in[0,1]$. Samples satisfying $s_i\geq\gamma_h$, $\gamma_e\leq s_i<\gamma_h$, and $s_i<\gamma_e$ are assigned high, medium, and low priority, with sampling weights $\pi_i=1.0$, $0.5$, and $0.2$, respectively. A weighted sampler draws samples with replacement, allowing high-priority hard samples to appear more frequently. Samples that remain unselected for a long period are restored to a high weight after a certain period to avoid forgetting.

\subsection{Optimization Objective}

BAMoE combines the expert loss, BDE loss, and entropy-alignment loss defined above and supervises the final prediction with the following task loss:
\begin{equation}
\mathcal{L}_{\mathrm{task}}=\frac{1}{B}\sum_{i\in\mathcal{B}}\left(\hat{y}_i-y_i\right)^2.
\end{equation}
The complete objective is
\begin{equation}
\mathcal{L}=\mathcal{L}_{\mathrm{task}}+\lambda_1\mathcal{L}_{\mathrm{expert}}+\lambda_2\mathcal{L}_{\mathrm{bde}}+\lambda_3\mathcal{L}_{\mathrm{align}},
\end{equation}
where $\lambda_1$, $\lambda_2$, and $\lambda_3$ are balancing hyperparameters. The four terms jointly support prediction of quality score, basic scoring capability of each expert, boundary-difficulty estimation, and the alignment of expert participation with boundary difficulty.

\section{Experiments}

\begin{table}[t]
    \centering
    {\small
    \setlength{\tabcolsep}{1pt}
    \begin{tabularx}{\columnwidth}{@{}l|*{3}{>{\centering\arraybackslash}X}|*{3}{>{\centering\arraybackslash}X}@{}}
        \toprule
        \multirow{2}{*}{\textbf{Methods}} & \multicolumn{3}{c|}{\textbf{Sp.Corr. ($\uparrow$)}} & \multicolumn{3}{c}{\textbf{MSE ($\downarrow$)}} \\
        & \textbf{TES} & \textbf{PCS} & \textbf{Avg.} & \textbf{TES} & \textbf{PCS} & \textbf{Avg.} \\
        \midrule
 MSCADC {\scriptsize\textcolor{gray}{[CVPR19]}} & 0.500 & 0.610 & 0.557 & 25.93 & 11.94 & 18.94 \\
 MS-LSTM {\scriptsize\textcolor{gray}{[TCSVT19]}} & 0.650 & 0.780 & 0.721 & 19.91 & 8.35 & 14.13 \\
 Action-Net {\scriptsize\textcolor{gray}{[MM20]}} & 0.694 & 0.700 & 0.697 & - & - & - \\
 M-BERT {\scriptsize\textcolor{gray}{[ICLR21]}} & 0.530 & 0.720 & 0.634 & 27.73 & 12.38 & 20.06 \\
 CoRe {\scriptsize\textcolor{gray}{[ICCV21]}} & 0.660 & 0.820 & 0.751 & 23.50 & 9.25 & 16.38 \\
 TPT {\scriptsize\textcolor{gray}{[ECCV22]}} & 0.570 & 0.760 & 0.676 & 27.50 & 11.25 & 19.38 \\
 GDLT$^*$ {\scriptsize\textcolor{gray}{[CVPR22]}} & 0.685 & 0.820 & 0.761 & 19.45 & 7.69 & 13.57 \\
 LUSD-Net {\scriptsize\textcolor{gray}{[MM23]}} & 0.679 & 0.823 & 0.760 & - & - & - \\
 MLP-Mixer {\scriptsize\textcolor{gray}{[AAAI23]}} & 0.680 & 0.820 & 0.759 & 19.57 & 7.96 & 13.77 \\
 SGN {\scriptsize\textcolor{gray}{[TMM23]}} & 0.700 & 0.830 & 0.773 & 19.05 & 7.96 & 13.51 \\
 CoFInAl$^*$ {\scriptsize\textcolor{gray}{[IJCAI24]}} & 0.716 & 0.843 & 0.788 & 20.88 & 8.13 & 14.51 \\
 PAMFN$^*$ {\scriptsize\textcolor{gray}{[TIP24]}} & \underline{0.754} & \underline{0.872} & \underline{0.822} & 19.62 & 6.96 & 13.29 \\
 VATP-Net {\scriptsize\textcolor{gray}{[TCSVT24]}} & 0.702 & 0.863 & 0.796 & - & - & - \\
 PHI {\scriptsize\textcolor{gray}{[TIP25]}} & 0.726 & 0.867 & 0.808 & - & - & - \\
 ASGTN$^*$ {\scriptsize\textcolor{gray}{[TCSVT25]}} & 0.703 & 0.845 & 0.784 & 19.21 & 7.72 & 13.47 \\
 QGVL {\scriptsize\textcolor{gray}{[TMM25]}} & 0.715 & 0.861 & 0.800 & \underline{18.81} & \underline{6.72} & \underline{12.77} \\
 BriMA$^{\dagger}$ {\scriptsize\textcolor{gray}{[CVPR26]}} & 0.727 & 0.791 & 0.761 & 18.83 & 9.08 & 13.96 \\
 MCMoE {\scriptsize\textcolor{gray}{[AAAI26]}} & \textbf{0.759} & \textbf{0.880} & \textbf{0.829} & \textbf{18.50} & \textbf{5.81} & \textbf{12.16} \\
 \rowcolor{highlight_blue} BAMoE(Ours) & \textcolor{bestblue}{\textbf{0.794}} & \textcolor{bestblue}{\textbf{0.882}} & \textcolor{bestblue}{\textbf{0.844}} & \textcolor{bestblue}{\textbf{14.30}} & \textcolor{bestblue}{\textbf{5.63}} & \textcolor{bestblue}{\textbf{9.97}} \\
        \bottomrule
    \end{tabularx}
    }
    \caption{Performance comparison with existing methods on Fis-V. \textcolor{bestblue}{\textbf{Blue}}, \textbf{bold}, and \underline{underline} denote the best, second-best, and third-best results, respectively. $*$ denotes results reproduced with official code; $\dagger$ denotes BriMA results reproduced after completing the incomplete official code; $\ddagger$ denotes officially reported MLAVL results obtained without the self-annotated textual knowledge graph for a fair comparison. The same notation applies to the following tables.}
    \label{tab:fisv}
\end{table}

\begin{table*}[t]
    \centering
    {\small
    \setlength{\tabcolsep}{2pt}
        \begin{tabularx}{\textwidth}{@{}>{\raggedright\arraybackslash}p{0.17\textwidth}|*{5}{>{\centering\arraybackslash}X}|*{5}{>{\centering\arraybackslash}X}@{}}
            \toprule
            \multirow{2}{*}{\textbf{Methods}} &
            \multicolumn{5}{c|}{\textbf{Sp.Corr. ($\uparrow$)}} &
            \multicolumn{5}{c}{\textbf{MSE ($\downarrow$)}} \\
            & \textbf{Ball} & \textbf{Clubs} & \textbf{Hoop} & \textbf{Ribbon} & \textbf{Avg.} &
            \textbf{Ball} & \textbf{Clubs} & \textbf{Hoop} & \textbf{Ribbon} & \textbf{Avg.} \\
            \midrule
 MS-LSTM {\scriptsize\textcolor{gray}{[TCSVT19]}} & 0.621 & 0.661 & 0.670 & 0.695 & 0.663 & 7.52 & 6.04 & 6.16 & 6.39 & 6.53 \\
 Action-Net {\scriptsize\textcolor{gray}{[MM20]}} & 0.684 & 0.737 & 0.733 & 0.754 & 0.728 & 9.55 & 6.36 & 5.56 & 8.15 & 7.41 \\
 GDLT$^*$ {\scriptsize\textcolor{gray}{[CVPR22]}} & 0.746 & 0.802 & 0.765 & 0.741 & 0.765 & 7.07 & 5.20 & 6.30 & \underline{5.23} & 5.95 \\
 MLP-Mixer {\scriptsize\textcolor{gray}{[AAAI23]}} & 0.677 & 0.708 & 0.778 & 0.706 & 0.719 & 6.75 & 5.81 & 5.94 & 6.87 & 6.34 \\
 CoFInAl$^*$ {\scriptsize\textcolor{gray}{[IJCAI24]}} & 0.809 & 0.806 & 0.804 & 0.810 & 0.807 & 5.81 & 5.42 & 5.81 & 6.18 & 5.81 \\
 PAMFN$^*$ {\scriptsize\textcolor{gray}{[TIP24]}} & 0.757 & \textcolor{bestblue}{\textbf{0.825}} & \underline{0.836} & \underline{0.846} & 0.819 & 6.14 & 5.25 & \textcolor{bestblue}{\textbf{3.69}} & 6.63 & 5.43 \\
 VATP-Net {\scriptsize\textcolor{gray}{[TCSVT24]}} & 0.800 & 0.810 & 0.780 & 0.769 & 0.790 & - & - & - & - & - \\
 PHI {\scriptsize\textcolor{gray}{[TIP25]}} & \textbf{0.818} & 0.803 & 0.812 & 0.805 & 0.810 & - & - & - & - & - \\
 ASGTN$^*$ {\scriptsize\textcolor{gray}{[TCSVT25]}} & 0.792 & \textcolor{bestblue}{\textbf{0.825}} & 0.784 & 0.793 & 0.799 & 7.07 & 5.25 & 6.37 & 5.49 & 6.05 \\

 MLAVL$^{\ddagger}$ {\scriptsize\textcolor{gray}{[CVPR25]}} & - & - & - & - & 0.802 & - & - & - & - & 5.07 \\
 
 QGVL {\scriptsize\textcolor{gray}{[TMM25]}} & \textcolor{bestblue}{\textbf{0.824}} & \underline{0.812} & 0.825 & 0.834 & \underline{0.824} & \textbf{4.91} & \textbf{4.40} & \underline{4.68} & \underline{5.23} & \textbf{4.81} \\

 BriMA$^{\dagger}$ {\scriptsize\textcolor{gray}{[CVPR26]}} & 0.779 & 0.729 & 0.835 & 0.777 & 0.783 & \textcolor{bestblue}{\textbf{4.54}} & 5.40 & \textbf{4.63} & 5.65 & 5.06 \\
 
 MCMoE {\scriptsize\textcolor{gray}{[AAAI26]}} & 0.806 & \textbf{0.815} & \textbf{0.845} & \textbf{0.890} & \textbf{0.842} & 5.66 & \textcolor{bestblue}{\textbf{4.22}} & 5.62 & \textbf{3.89} & \underline{4.85} \\

 \rowcolor{highlight_blue} BAMoE(Ours) & \underline{0.817} & 0.795 & \textcolor{bestblue}{\textbf{0.849}} & \textcolor{bestblue}{\textbf{0.901}} & \textcolor{bestblue}{\textbf{0.846}} & \underline{5.38} & \underline{5.19} & 4.76 & \textcolor{bestblue}{\textbf{3.50}} & \textcolor{bestblue}{\textbf{4.71}} \\
            \bottomrule
        \end{tabularx}
    }
    \caption{Performance comparison with existing methods on RG.}
    \label{tab:rg}
\end{table*}

\begin{table*}[t]
    \centering
    {\small
    \setlength{\tabcolsep}{0.7pt}
        \begin{tabularx}{\textwidth}{@{}l|*{8}{>{\centering\arraybackslash}X}|*{8}{>{\centering\arraybackslash}X}@{}}
            \toprule
            \multirow{2}{*}{\textbf{Methods}} &
            \multicolumn{8}{c|}{\textbf{Sp.Corr. ($\uparrow$)}} &
            \multicolumn{8}{c}{\textbf{MSE ($\downarrow$)}} \\
            & \textbf{TES} & \textbf{PCS} & \textbf{SS} & \textbf{TR} & \textbf{PE} & \textbf{CO} & \textbf{IN} & \textbf{Avg.} &
            \textbf{TES} & \textbf{PCS} & \textbf{SS} & \textbf{TR} & \textbf{PE} & \textbf{CO} & \textbf{IN} & \textbf{Avg.} \\
            \midrule
 MSCADC {\scriptsize\textcolor{gray}{[CVPR19]}} & 0.770 & 0.700 & 0.690 & 0.690 & 0.710 & 0.680 & 0.710 & 0.708 & 148.02 & 15.47 & 0.51 & 0.57 & 0.78 & 0.55 & 0.60 & 23.79 \\
 MS-LSTM {\scriptsize\textcolor{gray}{[TCSVT19]}} & 0.860 & 0.800 & 0.770 & 0.780 & 0.760 & 0.790 & 0.780 & 0.794 & 94.55 & 11.03 & 0.45 & 0.49 & 0.76 & 0.43 & 0.47 & 15.45 \\
 M-BERT {\scriptsize\textcolor{gray}{[ICLR21]}} & 0.790 & 0.750 & 0.800 & 0.810 & 0.800 & 0.800 & 0.760 & 0.788 & 131.28 & 15.28 & 0.44 & 0.43 & 0.67 & 0.47 & 0.55 & 21.30 \\
 CoRe {\scriptsize\textcolor{gray}{[ICCV21]}} & 0.880 & 0.840 & 0.810 & 0.830 & 0.810 & 0.830 & 0.800 & 0.830 & 103.50 & 9.85 & 0.41 & 0.37 & 0.81 & 0.38 & 0.41 & 16.53 \\
 TPT {\scriptsize\textcolor{gray}{[ECCV22]}} & 0.880 & 0.830 & 0.820 & 0.820 & 0.810 & 0.820 & 0.810 & 0.829 & 80.00 & 8.88 & 0.34 & 0.37 & 0.63 & 0.34 & 0.39 & 12.99 \\
 GDLT$^*$ {\scriptsize\textcolor{gray}{[CVPR22]}} & \underline{0.891} & 0.841 & 0.850 & 0.847 & 0.829 & 0.840 & 0.827 & 0.848 & 80.41 & 10.40 & 0.34 & 0.37 & 0.66 & 0.38 & 0.41 & 13.28 \\
 MLP-Mixer {\scriptsize\textcolor{gray}{[AAAI23]}} & 0.880 & 0.820 & 0.800 & 0.810 & 0.800 & 0.810 & 0.810 & 0.821 & 81.24 & 9.47 & 0.35 & 0.35 & 0.62 & 0.37 & 0.39 & 13.26 \\
 SGN {\scriptsize\textcolor{gray}{[TMM23]}} & 0.890 & 0.850 & 0.840 & 0.850 & 0.820 & 0.850 & 0.830 & 0.849 & 79.08 & 8.40 & 0.31 & \underline{0.32} & 0.61 & \underline{0.33} & 0.37 & 12.77 \\
 CoFInAl$^*$ {\scriptsize\textcolor{gray}{[IJCAI24]}} & 0.880 & 0.848 & 0.857 & 0.853 & 0.827 & 0.853 & 0.830 & 0.851 & 81.75 & 10.09 & 0.33 & 0.36 & 0.63 & 0.36 & 0.40 & 13.42 \\
 PAMFN$^*$ {\scriptsize\textcolor{gray}{[TIP24]}} & 0.880 & \underline{0.875} & \underline{0.872} & \underline{0.877} & 0.857 & 0.866 & \underline{0.861} & 0.870 & 84.36 & 7.96 & 0.29 & \textbf{0.30} & \underline{0.56} & \underline{0.33} & \underline{0.34} & 13.45 \\
 ASGTN$^*$ {\scriptsize\textcolor{gray}{[TCSVT25]}} & 0.882 & 0.837 & 0.847 & 0.844 & 0.825 & 0.839 & 0.831 & 0.845 & 80.42 & 10.65 & 0.34 & 0.38 & 0.65 & 0.37 & 0.41 & 13.32 \\

 MLAVL$^{\ddagger}$ {\scriptsize\textcolor{gray}{[CVPR25]}} & 0.879 & 0.869 & - & - & - & - & - & - & \textbf{70.05} & 7.53 & - & - & - & - & - & - \\
 
 QGVL {\scriptsize\textcolor{gray}{[TMM25]}} & 0.890 & \textbf{0.880} & 0.870 & 0.870 & \underline{0.860} & \underline{0.870} & 0.850 & \underline{0.871} & 78.55 & \textbf{7.15} & \underline{0.28} & \textbf{0.30} & 0.59 & \textbf{0.31} & \textbf{0.33} & \underline{12.50} \\

 BriMA$^{\dagger}$ {\scriptsize\textcolor{gray}{[CVPR26]}} & 0.883 & 0.799 & 0.794 & 0.793 & 0.801 & 0.796 & 0.790 & 0.811 & 82.95 & 24.48 & 0.51 & 0.52 & 0.66 & 0.53 & 0.53 & 15.74 \\
 
 MCMoE {\scriptsize\textcolor{gray}{[AAAI26]}} & \textbf{0.900} & 0.872 & \textbf{0.876} & \textbf{0.882} & \textbf{0.872} & \textbf{0.886} & \textbf{0.874} & \textbf{0.881} & \underline{71.69} & \underline{7.43} & \textbf{0.26} & \textcolor{bestblue}{\textbf{0.26}} & \textbf{0.52} & \textcolor{bestblue}{\textbf{0.26}} & \textcolor{bestblue}{\textbf{0.29}} & \textbf{11.53} \\

 \rowcolor{highlight_blue} BAMoE(Ours) & \textcolor{bestblue}{\textbf{0.910}} & \textcolor{bestblue}{\textbf{0.888}} & \textcolor{bestblue}{\textbf{0.894}} & \textcolor{bestblue}{\textbf{0.891}} & \textcolor{bestblue}{\textbf{0.889}} & \textcolor{bestblue}{\textbf{0.892}} & \textcolor{bestblue}{\textbf{0.890}} & \textcolor{bestblue}{\textbf{0.894}} & \textcolor{bestblue}{\textbf{67.84}} & \textcolor{bestblue}{\textbf{6.87}} & \textcolor{bestblue}{\textbf{0.25}} & \textcolor{bestblue}{\textbf{0.26}} & \textcolor{bestblue}{\textbf{0.46}} & \textcolor{bestblue}{\textbf{0.26}} & \textcolor{bestblue}{\textbf{0.29}} & \textcolor{bestblue}{\textbf{10.89}} \\
            \bottomrule
        \end{tabularx}
    }
    \caption{Performance comparison with existing methods on FS1000.}
    \label{tab:fs1000}
\end{table*}

This section evaluates BAMoE through performance comparison, component ablation, and visualization analysis, focusing on its overall performance, the contributions of key components, and the operating principles of its mechanisms.

\subsection{Datasets and Metrics}

We evaluate BAMoE on three public AQA benchmarks, namely Fis-V \cite{xu2019learning}, RG \cite{zeng2024multimodal}, and FS1000 \cite{xia2023skating}. These datasets cover multiple figure skating scoring criteria and multiple rhythmic gymnastics apparatus categories and provide multimodal data with fine-grained score annotations. Following standard AQA practice, we report Spearman's rank correlation (Sp.Corr., higher is better) to measure ranking consistency and mean squared error (MSE, lower is better) to measure regression error, with averaged Sp.Corr. computed by Fisher $z$ transformation. Detailed descriptions of the datasets and evaluation metrics are provided in the appendix included in the supplementary material.

\subsection{Experimental Settings}

All experiments are implemented in PyTorch and run on NVIDIA V100 GPUs. In the order Fis-V/FS1000/RG, the sequence lengths $T$ are 145/130/70, the numbers of experts $K$ are 8/4/8, and the initial learning rates are $8\times10^{-4}$/$6\times10^{-4}$/$1.1\times10^{-4}$. We set the score margin $\delta=0.1$ and temperature bounds $(\tau_{\min},\tau_{\max})=(0.05,1.0)$ for all datasets. The balancing hyperparameters of loss function $(\lambda_1,\lambda_2,\lambda_3)$ are $(0.1,0.15,0.1)$, $(0.6,0.1,0.5)$, and $(0.15,0.3,0.04)$ for Fis-V, FS1000, and RG, respectively. Models on all datasets are trained for 100 epochs. Additional implementation details are provided in the appendix included in the supplementary material.

\subsection{Performance Comparison}

To validate BAMoE, we compare it with three groups of representative baselines:
\par\noindent
1) \emph{Unimodal temporal modeling}: MSCADC \cite{Parmar_2019_CVPR}, MS-LSTM \cite{xu2019learning}, Action-Net \cite{zeng2020hybrid}, CoRe \cite{yu2021group}, TPT \cite{bai2022action}, GDLT \cite{xu2022likert}, LUSD-Net \cite{ji2023localization}, CoFInAl \cite{zhou2024cofinal}, PHI \cite{zhou2025phi}, and ASGTN \cite{liu2025adaptive}.
\par\noindent
2) \emph{Multimodal fusion}: M-BERT \cite{2021Parameter}, MLP-Mixer \cite{xia2023skating}, PAMFN \cite{zeng2024multimodal}, BriMA \cite{zhou2026brima}, and MCMoE \cite{xu2026mcmoe}.
\par\noindent
3) \emph{Semantic enhancement}: SGN \cite{du2023learning}, VATP-Net \cite{gedamu2024visual}, MLAVL \cite{0Language}, and QGVL \cite{xu2025quality}.
\par\noindent

Tables \ref{tab:fisv}--\ref{tab:fs1000} show that BAMoE achieves the best average Sp.Corr. and average MSE on all three datasets. Three observations can be drawn. i) Allocating more inference and training effort to hard samples effectively improves ranking consistency while also enhancing regression accuracy. ii) Together, BDE, DCR, and BPT form a coordinated mechanism for difficulty estimation, expert routing, and training sampling. BDE predicts boundary difficulty, DCR adjusts the effective expert count through temperature modulation, and BPT increases the sampling frequency of high-priority samples. Benefiting from this mechanism, BAMoE outperforms the MoE-based MCMoE in both average Sp.Corr. and average MSE. iii) BAMoE achieves the best average performance under different AQA scenarios, indicating that BAMoE can adapt to different action types, scoring criteria, and sample score distributions, while requiring no additional manual annotations.

\subsection{Ablation Study}

To verify the contribution of each component, we conduct ablation experiments on Fis-V, with results shown in Table~\ref{tab:ablation}. Specifically, w/o BDE removes the BDE and fixes the boundary difficulty $\hat{d}_i$ to 0.5; w/o DCR replaces DCR with a traditional soft router that does not use temperature; w/o MoE bypasses both the experts and router; and w/o BPT replaces BPT with standard mini-batch sampling. The remaining variants remove only the corresponding loss terms.

Table \ref{tab:ablation} shows that all components contribute positively to BAMoE. Replacing DCR with a traditional soft router significantly degrades performance, showing that DCR's regulation of expert participation through boundary difficulty and temperature is superior to traditional routing. The results w/o BDE or $\mathcal{L}_{\mathrm{bde}}$ indicate that BAMoE depends on reliable boundary-difficulty estimation, which is the prerequisite and foundation for the subsequent process. The results w/o MoE or BPT verifies the value of the MoE structure and high-frequency sampling of high-priority samples, respectively. $\mathcal{L}_{\mathrm{expert}}$ maintains the basic capability of each expert, while $\mathcal{L}_{\mathrm{align}}$ constrains the difficulty-dependent routing pattern.

\subsection{Visualization Analysis}

To further verify the core mechanisms of BAMoE, we conduct several visualization analyses.

\begin{figure}[t]
    \centering
    \includegraphics[width=\columnwidth]{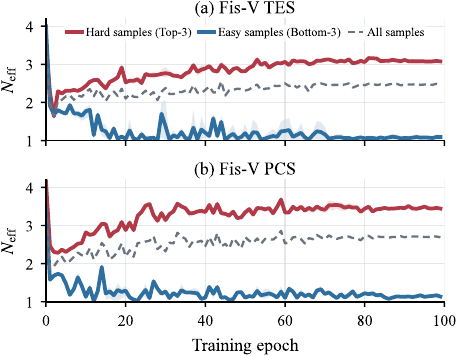}
    \caption{Effective expert count ($N_{\mathrm{eff}}$) dynamics on Fis-V. The red and blue curves show the average $N_{\mathrm{eff}}$ for the three test samples with the highest and the three with the lowest boundary difficulty, respectively, while the shaded regions indicate the corresponding ranges. The dashed gray curve shows the average $N_{\mathrm{eff}}$ across all test samples.}
    \label{fig:neff_dynamics}
\end{figure}

Figure \ref{fig:neff_dynamics} first visualizes the changes in effective expert count $N_{\mathrm{eff}}$ during training for samples with different boundary difficulty. The blue bottom-3 curve gradually converges to $N_{\mathrm{eff}}\approx1$, indicating nearly one-hot routing for these three easiest samples. Although all experts participate in the forward pass for these easy samples, exactly one expert has a routing weight close to 1, while the others have weights near 0, yielding $N_{\mathrm{eff}}\approx1$. The gray and red curves show similar patterns, demonstrating that the soft-routing DCR effectively controls the number of contributing experts according to sample difficulty.

\begin{figure}[t]
    \centering
    \includegraphics[width=\columnwidth]{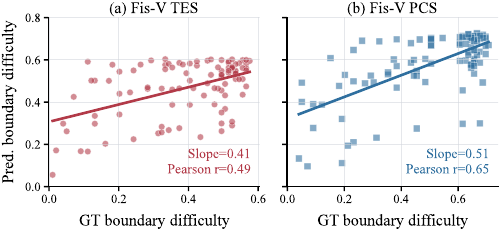}
    \caption{Correlation between predicted and ground-truth boundary difficulty on Fis-V. Note that the ground-truth boundary difficulty in the visualization is calculated based on all test set samples, which slightly differs from the batch built one used for supervising BDE.}
    \label{fig:bde_corr}
\end{figure}

Figure \ref{fig:bde_corr} then shows the relationship between predicted boundary difficulty $\hat{d}_i$ and ground-truth boundary difficulty $d_i$, examining whether BDE can identify samples in ranking uncertainty boundaries and estimate their difficulty. The positive linear trend and the Pearson correlation coefficient indicate that BDE effectively predicts boundary difficulty from coarse-grained temporal features.

\begin{figure}[t]
    \centering
    \includegraphics[width=\columnwidth]{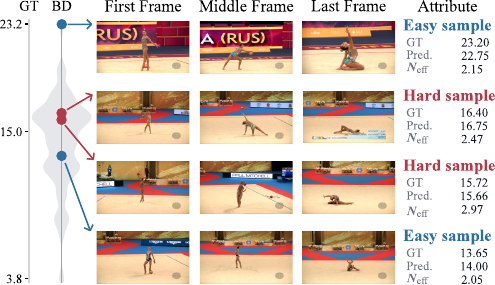}
    \caption{Case study on RG. Compared with low boundary difficulty samples , high boundary difficulty samples lie in denser score regions, have greater ranking difficulty and larger $N_{\mathrm{eff}}$. GT denotes the ground-truth quality score, BD denotes the ground-truth boundary difficulty, and Pred. denotes the quality score predicted by BAMoE.}
    \label{fig:case_study}
\end{figure}

Finally, Figure \ref{fig:case_study} visualizes two samples with low boundary difficulty and two with high boundary difficulty from the RG dataset. The ground-truth boundary difficulty represented by the density curve on the left shows that hard samples lie in denser score regions, exhibit greater ranking difficulty, and have larger $N_{\mathrm{eff}}$. In contrast, easy samples lie in relatively sparse regions and have lower $N_{\mathrm{eff}}$. Together, these visualizations show that BDE can estimate boundary difficulty and that DCR translates this difficulty into dynamic, sample-adaptive expert allocation. Further analyses of DCR, pairwise ranking comparison, hyperparameter sensitivity, and computational cost are provided in the supplementary material.

\begin{table}[t]
    \centering
    {\small
    \setlength{\tabcolsep}{3pt}
    \begin{tabular*}{\columnwidth}{@{\extracolsep{\fill}}l|ccc@{}}
        \toprule
        \textbf{Variant} & \textbf{TES} & \textbf{PCS} & \textbf{Avg.} \\
        \midrule
        w/o BDE & 0.699/17.74 & 0.832/7.40 & 0.774/12.57 \\
        w/o DCR & 0.732/17.16 & 0.834/7.91 & 0.789/12.54 \\
        w/o MoE & 0.689/18.96 & 0.847/6.78 & 0.780/12.87 \\
        w/o BPT & 0.731/17.01 & 0.849/7.09 & 0.798/12.05 \\
        w/o $\mathcal{L}_{\mathrm{expert}}$ & 0.757/15.72 & 0.848/7.33 & 0.807/11.53 \\
        w/o $\mathcal{L}_{\mathrm{align}}$ & 0.731/17.93 & 0.861/6.90 & 0.806/12.42 \\
        w/o $\mathcal{L}_{\mathrm{bde}}$ & 0.731/16.78 & 0.837/8.05 & 0.790/12.42 \\
        \midrule
        \textbf{BAMoE} & \textbf{0.794/14.30} & \textbf{0.882/5.63} & \textbf{0.844/9.97} \\
        \bottomrule
    \end{tabular*}
    }
    \caption{Ablation results on Fis-V. Each variant reports Sp.Corr./MSE.}
    \label{tab:ablation}
\end{table}

\section{Conclusion}

This paper proposes Boundary-Aware Mixture of Experts (BAMoE) to explicitly identify and model boundary samples that have higher ranking uncertainty in AQA. BAMoE predicts boundary difficulty through BDE without requiring additional manual annotations and uses DCR to convert it into a softmax temperature, such that samples with high boundary difficulty activate more effective experts to capture fine-grained quality differences. Meanwhile, BPT increases the training frequency of high-priority samples while maintaining the anti-forgetting of low-priority samples. Experimental results demonstrate that BAMoE achieves performance superior or comparable to that of existing methods across diverse action types and scoring criteria. Component ablation and visualization analyses also validate the effectiveness of BDE, DCR, and BPT, indicating that transforming expert collapse into a boundary-aware capacity allocation can enhance ranking discrimination for hard cases in AQA.

\section{Acknowledgments}
This study is partially supported by the National Natural Science Foundation of China (62276082, 62676113), the Natural Science Foundation of Jiangsu Province (BK20261749), the Shenzhen Science and Technology Research and Development Fund (KJZD20240903102802003), and the Guangdong Provincial Key Laboratory of Artificial General Intelligence and Large Models (2026B1212010005). The study is also supported by the Analysis and Testing Center at Harbin Institute of Technology, Shenzhen.

\bibliography{aaai2027}

\newpage
\appendix
\setcounter{equation}{0}
\setcounter{table}{0}
\renewcommand{\thetable}{A\arabic{table}}
\providecommand{\theHtable}{}
\renewcommand{\theHtable}{A\arabic{table}}
\setcounter{figure}{0}
\renewcommand{\thefigure}{A\arabic{figure}}
\providecommand{\theHfigure}{}
\renewcommand{\theHfigure}{A\arabic{figure}}
\section{Appendix}
\label{app:exp_details}
\raggedbottom

\subsection{Datasets}

\textbf{Fis-V.} Fis-V \cite{xu2019learning} contains 500 international figure-skating competition videos, each approximately 2 minutes and 50 seconds long after non-performance intervals are removed. Following the standard split, 400 videos are used for training and 100 for testing. Each performance is annotated with a Total Element Score (TES) and a Program Component Score (PCS). TES emphasizes the execution quality of technical elements, whereas PCS reflects presentation, composition, and musical interpretation.

\textbf{Rhythmic Gymnastics.} RG \cite{zeng2020hybrid} contains 1,000 rhythmic gymnastics performance videos from four apparatus categories: ball, clubs, hoop, and ribbon. Each category contains 200 training videos and 50 test videos. Each video lasts approximately 1 minute and 35 seconds after retaining the core routine. Compared with figure skating, RG exhibits rich variation in movement amplitude and apparatus~dynamics.

\textbf{FS1000.} FS1000 \cite{xia2023skating} contains 1,247 figure-skating videos, with 1,000 for training and 247 for testing. Each video typically has about 5,000 frames at 25 FPS. It provides seven scoring criteria: Total Element Score (TES), Program Component Score (PCS), Skating Skills (SS), Transitions (TR), Performance (PE), Composition (CO), and Interpretation of Music (IN). These criteria test how well AQA methods generalize across technical and artistic \mbox{scoring standards}.

\subsection{Data Preprocessing}

\paragraph{Label normalization.}
Score ranges vary across datasets, complicating regression training. Following previous studies \cite{zeng2020hybrid,xu2022likert,zeng2024multimodal,zhou2024cofinal,xu2026mcmoe}, we use a scaling factor $\xi$ to normalize all score labels to $[0,1]$. This normalization also gives the score margin used to define boundary difficulty a comparable numerical meaning across datasets and scoring criteria. For a raw score $y_i^{\mathrm{raw}}$, the normalized label is $y_i=y_i^{\mathrm{raw}}/\xi$. In our implementation, $\xi=25$ for all RG apparatus categories and $\xi=45$ for both \mbox{Fis-V} scoring criteria. For FS1000, $\xi=130$ and $60$ for TES and PCS, respectively, and $\xi=10$ for SS/TR/PE/CO/IN. To ensure fair comparison with other methods when reporting MSE, predictions $\hat{y}_i$ and labels $y_i$ are mapped back to the original scale by multiplying them by $\xi$. Spearman correlation is unaffected by this positive rescaling.

\paragraph{Feature extraction.}
We follow the preprocessing protocol of prior multimodal AQA methods \cite{xia2023skating,zeng2024multimodal,xu2026mcmoe}. For Fis-V and RG, each video and its optical flow are divided into non-overlapping 32-frame segments, and the audio is partitioned into the corresponding temporal intervals. Frozen VST, I3D, and AST backbones extract RGB, flow, and audio features of dimensions 1024, 1024, and 768, respectively. For FS1000, the original data are divided into multiple 5-second multimodal segments with a 3-second overlap, and TimeSformer, I3D, and AST process each multimodal segment to produce features of dimensions 768, 1024, and 768, respectively.

\newpage

To facilitate batch processing, we fix the sequence lengths of Fis-V, FS1000, and RG to 145, 130, and 70, respectively. Sequences longer than the target length are cropped, whereas shorter sequences are padded with zero vectors at the end. Thus, all three modalities have a fixed temporal length before their modality-specific projections.

\subsection{More Implementation Details}

All modality features are projected to the shared dimension $D=128$ before being processed by $E_s(\cdot)$. The shared temporal encoder $E_s(\cdot)$ contains one Transformer Encoder layer with four attention heads. In the order Fis-V/FS1000/RG, the feed-forward dimensions of temporal expert $E_k(\cdot)$ are 384/384/128, the batch sizes are 16/16/8, and the thresholds of BPT $(\gamma_h,\gamma_e)$ applied to $s_i$ are $(0.75,0.35)$, $(0.7,0.2)$, and $(0.75,0.2)$, respectively. BPT starts after a warm-up period of $W=10$ epochs. Its sampling weights are refreshed every $R=5$ epochs, and the anti-forgetting interval is set to $G=10$ epochs. The values of $\alpha$ for Fis-V/FS1000/RG are 0.6/0.6/0.75, respectively. We use AdamW with cosine learning rate decay to a minimum learning rate of $5\times10^{-6}$ for all datasets.

\subsection{Metrics}

Consistent with prior AQA work \cite{zeng2024multimodal,xu2025quality}, we use mean squared error (MSE) and Spearman's rank correlation (Sp.Corr.) to evaluate model performance. MSE reflects absolute prediction accuracy. In contrast, Sp.Corr. measures consistency between the predicted and ground-truth quality rankings and is the most widely used and practically valuable metric in AQA.

For a set containing $N$ samples, MSE is defined as
\begin{equation}
\mathrm{MSE}=\frac{1}{N}\sum_{i=1}^{N}\left(\hat{y}_i-y_i\right)^2,
\end{equation}
where $\hat{y}_i$ and $y_i$ are the predicted and ground-truth scores of the $i$-th sample, respectively. A lower MSE indicates that the predicted scores are closer to the ground-truth scores.

\begin{table}[!t]
    \centering
    \small
    \renewcommand{\arraystretch}{1.16}
    \begin{tabular*}{\columnwidth}
        {@{\extracolsep{\fill}}ccccc@{}}
        \toprule
        Hyperparameter & Value & TES & PCS & Avg. \\
        \midrule

        \multirow{5}{*}{$\delta$}
        & 0.05 & 0.900 & 0.878 & 0.890 \\
        & 0.10 & \textbf{0.910} & \textbf{0.888} & \textbf{0.900} \\
        & 0.15 & 0.899 & 0.882 & 0.891 \\
        & 0.20 & 0.903 & 0.874 & 0.889 \\
        & 0.25 & 0.900 & 0.881 & 0.891 \\
        \midrule

        \multirow{5}{*}{$K$}
        & 4  & \textbf{0.910} & \textbf{0.888} & \textbf{0.900} \\
        & 6  & 0.888 & 0.865 & 0.877 \\
        & 8  & 0.894 & 0.861 & 0.879 \\
        & 10 & 0.897 & 0.875 & 0.886 \\
        & 12 & 0.897 & 0.869 & 0.884 \\
        \midrule

        \multirow{5}{*}{$\tau_{\min}$}
        & 0.01 & 0.905 & 0.883 & 0.895 \\
        & 0.05 & \textbf{0.910} & \textbf{0.888} & \textbf{0.900} \\
        & 0.10 & 0.901 & 0.882 & 0.892 \\
        & 0.15 & 0.900 & 0.885 & 0.893 \\
        & 0.20 & 0.904 & 0.885 & 0.895 \\
        \midrule

        \multirow{5}{*}{$\tau_{\max}$}
        & 0.50 & 0.901 & 0.880 & 0.891 \\
        & 1.00 & \textbf{0.910} & \textbf{0.888} & \textbf{0.900} \\
        & 1.50 & 0.903 & 0.874 & 0.889 \\
        & 2.00 & 0.901 & 0.878 & 0.890 \\
        & 2.50 & 0.903 & 0.876 & 0.890 \\
        \midrule

        \multirow{5}{*}{$\alpha$}
        & 0.55 & 0.899 & 0.883 & 0.891 \\
        & 0.60 & \textbf{0.910} & \textbf{0.888} & \textbf{0.900} \\
        & 0.65 & 0.902 & 0.877 & 0.890 \\
        & 0.70 & 0.902 & 0.883 & 0.893 \\
        & 0.75 & 0.904 & 0.878 & 0.892 \\
        \midrule

        \multirow{5}{*}{Batch size}
        & 4 & 0.893 & 0.863 & 0.879 \\
        & 8 & 0.897 & 0.867 & 0.883 \\
        & 16 & \textbf{0.910} & \textbf{0.888} & \textbf{0.900} \\
        & 32 & 0.898 & 0.877 & 0.888 \\
        & 64 & 0.897 & 0.872 & 0.885 \\
        \bottomrule
    \end{tabular*}
    \caption{Hyperparameter sensitivity on FS1000. TES, PCS, and Avg. denote the corresponding Sp.Corr. results, and the best result in each group is bolded.}
    \label{tab:fs1000_sensitivity}
\end{table}

Spearman's rank correlation is defined as
\begin{equation}
\rho = 1-\frac{6\sum_{i=1}^{N}r_i^2}{N(N^2-1)},
\end{equation}
where $r_i$ is the rank difference between the ground-truth and predicted rankings of the $i$-th sample, and $N$ is the number of samples. A higher $\rho$ indicates that the model more accurately preserves the relative quality order among samples.

For results containing $C$ scoring criteria, average MSE is computed by arithmetic averaging, while average Sp.Corr. is computed using Fisher's $z$ transformation:
\begin{equation}
\bar{\rho}=\tanh\left(\frac{1}{C}\sum_{c=1}^{C}\operatorname{arctanh}(\rho_c)\right),
\end{equation}
where $\rho_c$ is the Spearman rank correlation for the $c$-th scoring criterion or action category. Compared with directly computing the arithmetic mean of Sp.Corr., Fisher's $z$ transformation reduces averaging bias in the high-correlation range.

\newpage

\subsection{Hyperparameter Sensitivity}

We evaluate hyperparameter sensitivity on FS1000. In each experiment, only the specified hyperparameter is varied while all others remain at their default values. The results are reported in Table~\ref{tab:fs1000_sensitivity}. The selected hyperparameter set achieves the highest average correlation in each group. Within the search ranges, the average Sp.Corr. varies by at most $0.011$ for $\delta$, $0.008$ for $\tau_{\min}$, $0.011$ for $\tau_{\max}$, and $0.010$ for $\alpha$, demonstrating stable performance and low sensitivity to these hyperparameters. The number of experts $K$ has a relatively larger effect because it directly determines the maximum model capacity. Nevertheless, the best result is achieved at \(K=4\), indicating that simply increasing the maximum model capacity does not necessarily improve performance. The key is to adaptively allocate the available capacity according to sample difficulty. The default batch size of 16 achieves the highest Sp.Corr. on both TES and PCS.

\newpage

\begingroup
\setlength{\abovedisplayskip}{11.5pt}
\setlength{\belowdisplayskip}{11.5pt}
\setlength{\abovedisplayshortskip}{6pt}
\setlength{\belowdisplayshortskip}{8pt}
\setlength{\jot}{6pt}
\subsection{Detailed Boundary-Prioritized Training}

To allocate more training resources to hard samples with high ranking uncertainty, we propose Boundary-Prioritized Training (BPT). BPT jointly considers the boundary difficulty and regression error to determine the sampling priority of each training sample, and uses weighted resampling to increase the frequency of high-priority samples.

\paragraph{Regression error.}
\hspace{0pt minus .5em}Let the training set be $\mathcal{D}=\{(x_i,y_i)\}_{i=1}^{N}$. For sample $i$, the predicted quality score is $\hat y_i$ and the predicted boundary difficulty is $\hat d_i$. Its absolute regression error is defined as
\begin{equation}
e_i=|\hat y_i-y_i|.
\end{equation}

\paragraph{Normalization.}
We normalize predicted boundary difficulty and absolute regression error separately using \mbox{min--max normalization}:
\begin{equation}
\begin{aligned}
\tilde d_i&=\frac{\hat d_i-\min_j\hat d_j}
{\max_j\hat d_j-\min_j\hat d_j+\epsilon},\\
\tilde e_i&=\frac{e_i-\min_j e_j}
{\max_j e_j-\min_j e_j+\epsilon}.
\end{aligned}
\label{eq:bpt_minmax_app}
\end{equation}
where $\epsilon=10^{-8}$ avoids division by zero.

\paragraph{Sampling priority.}
We then define the sampling-priority score of sample $i$ as
\begin{equation}
s_i=\alpha\tilde d_i+(1-\alpha)\tilde e_i,
\end{equation}
where $\alpha\in[0,1]$ balances boundary difficulty and regression error. Boundary difficulty reflects the ranking uncertainty of the local quality region in which a sample lies, whereas regression error reflects the model's current prediction deviation for that sample. Therefore, $s_i$ jointly captures the sample's ranking difficulty and current learning state. A larger $s_i$ indicates that the sample should be selected with higher priority in subsequent training.

\paragraph{Sampling weights.}
Using two thresholds $\gamma_h$ and $\gamma_e$, we divide samples into high-, medium-, and low-priority groups and assign the corresponding sampling weights:
\begin{equation}
\pi_i=
\begin{cases}
1.0, & s_i\geq\gamma_h,\\
0.5, & \gamma_e\leq s_i<\gamma_h,\\
0.2, & s_i<\gamma_e.
\end{cases}
\end{equation}

These weights are used as relative sampling probabilities. The weighted sampler draws exactly $N$ sample indices with replacement in each epoch. Consequently, high-priority samples may be selected multiple times within the same epoch and thus receive a higher training frequency. Meanwhile, the number of samples in each epoch remains equal to the original training-set size, namely $N$. BPT therefore does not increase the training cost, but instead reallocates the fixed training budget toward higher-priority samples.
\par\endgroup

\newpage

\paragraph{Warm-up and updates.}
BPT is disabled during the initial $W$ warm-up epochs, allowing the model to first acquire basic quality regression and boundary difficulty estimation capabilities. Starting from epoch $W$, the sampling weights are refreshed every $R$ epochs. At each refresh, $\hat d_i$ and $e_i$ for all \mbox{samples} are normalized, after which $s_i$ and $\pi_i$ \mbox{are recomputed}.

\paragraph{Anti-forgetting.}
To prevent low-priority samples from remaining unselected for a long period, we further introduce an anti-forgetting mechanism. Temporarily set $\pi_i=1.0$ for any sample not selected for more than $G$ epochs.

This mechanism prioritizes the allocation of training resources to hard samples while maintaining the basic coverage range of low-priority samples.

\subsection{Computational Cost}

\paragraph{Evaluation setup.}
We compare BAMoE with strong multimodal methods that have open source implementations on Fis-V, including MLP-Mixer \cite{xia2023skating}, PAMFN \cite{zeng2024multimodal}, QGVL \cite{xu2025quality}, BriMA \cite{zhou2026brima}, and MCMoE \cite{xu2026mcmoe}. All models follow the optimal settings in their original papers, and FLOPs \mbox{denote} the computational cost of a \mbox{single sample forward pass}.

\paragraph{Results.}
\hspace{0pt minus .5em}Among all compared multimodal models, BAMoE has the fewest parameters, using 33.1\% fewer than the second-smallest model, BriMA. The computational cost of our model is 2.556 G FLOPs, comparable to QGVL, lower than PAMFN and MCMoE, and $16.4\times$ lower than MLP-Mixer. Together with the best average Sp.Corr., these results show that BAMoE achieves a favorable accuracy--efficiency trade-off without relying on traditional sparse MoE.

\begin{table}[!h]
    \centering
    {\small \renewcommand{\arraystretch}{1.52}
    \setlength{\tabcolsep}{2pt}
    \begin{tabularx}{\columnwidth}{@{}>{\raggedright\arraybackslash}p{0.26\columnwidth}*{4}{>{\centering\arraybackslash}X}@{}}
        \toprule
        \textbf{Method} & \textbf{Modality} & \textbf{\#Params} & \textbf{\#FLOPs} & \textbf{Sp.Corr.} \\
        \midrule
        MLP-Mixer & V+A & 4.87M & 42.02G & 0.759 \\
        PAMFN & V+A+F & 17.96M & 2.67G & 0.822 \\
        QGVL & V+T & 10.83M & \textbf{2.50G} & 0.800 \\
        BriMA$\dagger$ & V+A+F & 4.54M & -- & 0.761 \\
        MCMoE & V+A+F & 9.39M & 2.92G & 0.829 \\
        \textbf{BAMoE (Ours)} & V+A+F & \textbf{3.04M} & 2.56G & \textbf{0.844} \\
        \bottomrule
    \end{tabularx}
    }
    \hyphenpenalty=1000 \caption{Computational cost and performance comparison on Fis-V. V, T, A, and F denote the video, text, audio, and optical-flow modality, respectively. The best results are~bolded. $\dagger$~denotes that the official BriMA repository provides incomplete code, which we completed for evaluation. Because BriMA involves conditional modality completion and continual-learning mechanisms, its computational cost for a single-sample forward pass is difficult to assess accurately. We therefore do not report its FLOPs, and the parameter count obtained from our completed implementation differs from that reported in the original paper.}
    \label{tab:complexity_fisv}
\end{table}

\setlength{\dbltextfloatsep}{25pt}
\begin{figure*}[!t]
    \centering \captionsetup{width=0.94\textwidth}
    \includegraphics[width=\textwidth,height=354pt]{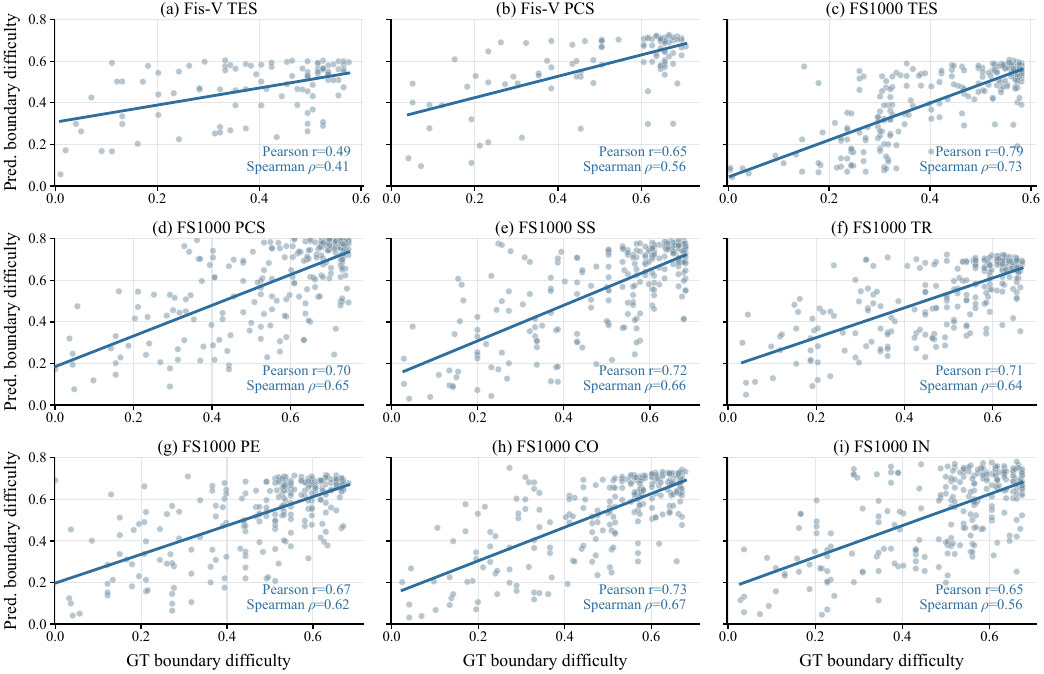}
    \caption{Boundary-difficulty estimation across nine scoring criteria on Fis-V and FS1000. For each criterion, \mbox{Spearman's} $\rho$ measures the rank correlation between the predicted boundary difficulty $\hat d_i$ and the ground-truth difficulty $d_i$, while Pearson's $r$ measures their linear correlation. As in the main-paper visualization, the ground-truth difficulty shown here is computed over the complete test set and therefore differs slightly from the batch-based target used to supervise BDE during training.}
    \label{fig:bde_corr_all_app}
\end{figure*}

\newpage

\subsection{More Analysis}

We analyze boundary difficulty, expert routing, and pairwise ranking errors.

\paragraph{Boundary difficulty.}
Figure~\ref{fig:bde_corr_all_app} extends the Fis-V analysis in the main paper to all nine criteria of Fis-V and FS1000. Every criterion exhibits a positive association between predicted and ground-truth boundary difficulty, with Pearson correlations ranging from $0.49$ to $0.79$ and Spearman correlations ranging from $0.41$ to $0.73$.

\paragraph{Scoring criteria.}
Although the correlation strength varies across criteria, the consistent rank association covers both technical scores (e.g., TES) and artistic or presentation-oriented scores (e.g., PCS, CO, and IN). This result indicates that, under diverse scoring semantics, BDE can effectively perceive ranking-uncertainty boundaries and estimate boundary difficulty, providing the foundation for the \mbox{subsequent modules}.

\newpage

\paragraph{Expert routing.}
Figure~\ref{fig:routing_app} divides samples into five equal-quantile groups according to predicted boundary difficulty, with Q1 and Q5 denoting the easiest and hardest groups, respectively. Across all four scoring criteria, $N_{\mathrm{eff}}$ rises steadily while the top-1 expert weight declines as boundary \mbox{difficulty increases}.

\paragraph{Effective capacity.}
Together, these trends show how routing changes as boundary difficulty increases. The routing weight spreads across more experts, allowing more of them to contribute to the fused representation.

\paragraph{Correlation with difficulty.}
On Fis-V, the Spearman correlations between predicted difficulty and $N_{\mathrm{eff}}$ are $0.978$ for TES and $0.989$ for PCS. On FS1000, the corresponding correlations are $0.994$ and $0.996$. DCR therefore maps the continuous BDE output to a continuous change in effective capacity, assigning broader expert collaboration to harder samples without changing the total expert pool.

\onecolumn

\noindent\begin{minipage}{\textwidth}
\centering
\includegraphics[width=\textwidth]{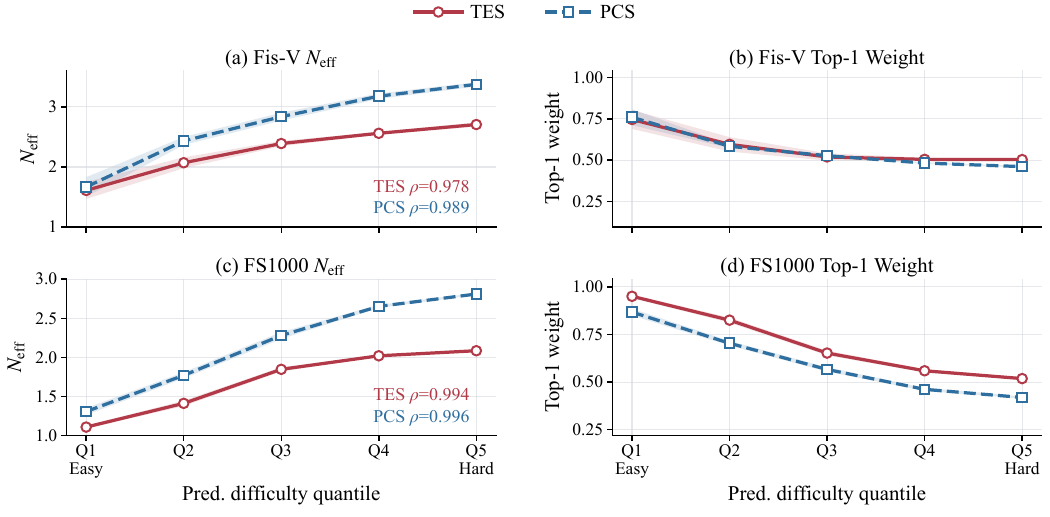}

\par
\begin{minipage}[t]{0.475\textwidth}
\captionsetup{position=bottom,skip=0pt}\captionof{figure}{Effective expert routing behavior on Fis-V and FS1000. The top and bottom rows report Fis-V and FS1000, respectively. Along the horizontal axis, Q1 (easy) to Q5~(hard) denote boundary-difficulty levels from low to high. The left column shows the change in effective expert count $N_{\mathrm{eff}}$, and the right column shows the change in top-1 routing weight. Red and blue curves denote TES and PCS, shaded regions indicate 95\% confidence intervals, and $\rho$ is the \mbox{Spearman} correlation between predicted difficulty and~$N_{\mathrm{eff}}$.}
    \label{fig:routing_app}

\end{minipage}\hfill
\begin{minipage}[t]{0.475\textwidth}
\vspace{0pt}\textbf{Expert allocation.} The bottom row of Figure~\ref{fig:routing_app} shows how the router handles the easiest FS1000 samples. The first quintile (Q1) comprises the 20\% of samples with the lowest predicted boundary difficulty. For the Total Element Score (TES), the red curves in panels (c) and (d) show that both the effective expert count and the top-1 routing weight are close to 1 in this group. A single expert thus receives nearly all the routing weight for these samples. The remaining experts contribute negligibly to the fused representation.

\end{minipage}
\end{minipage}\par

\vspace{25pt}

\noindent\begin{minipage}{\textwidth}
\centering
\includegraphics[width=\textwidth]{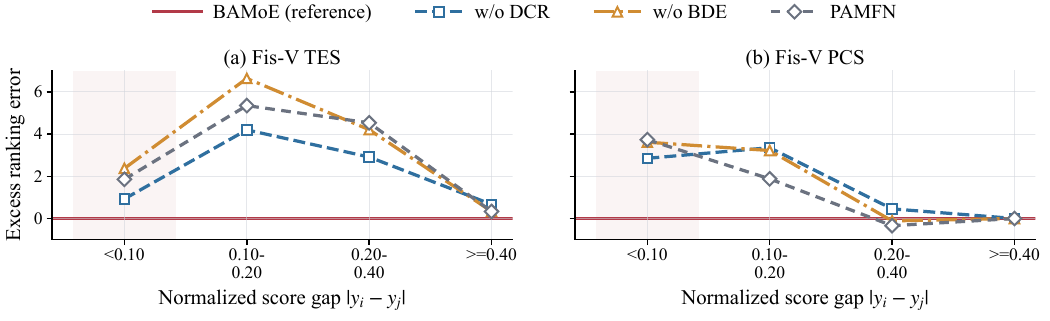}

\par
\begin{minipage}[t]{0.475\textwidth}
\captionsetup{position=bottom,skip=0pt}\captionof{figure}{Pairwise ranking error comparison on Fis-V. The vertical axis is each comparison method's ranking error minus that of BAMoE in percentage points (pp). Positive values indicate higher error than BAMoE, and the red zero line represents BAMoE. The horizontal axis groups pairs by their normalized score gap $|y_i-y_j|$. The shaded interval highlights pairs with $|y_i-y_j|<\delta$, where $\delta=0.10$. Under our definition of boundary difficulty, these small score gaps correspond to the greatest ranking uncertainty.}
    \label{fig:boundary_pairwise_app}

\end{minipage}\hfill
\begin{minipage}[t]{0.475\textwidth}
\vspace{0pt}\textbf{Ranking errors.} Figure~\ref{fig:boundary_pairwise_app} compares excess ranking errors across score gaps. Compared with w/o DCR, w/o BDE, and PAMFN \cite{zeng2024multimodal}, BAMoE shows clear advantages for pairs with small score gaps, while the differences become negligible as the score gap increases. Pairs with large score gaps are relatively easy to distinguish, leaving little room for further improvement in ranking accuracy. These results support our focus on improving the ranking of boundary samples.

\end{minipage}
\end{minipage}\par

\end{document}